\documentclass[journal]{IEEEtran}
\usepackage[utf8]{inputenc}
\usepackage[T1]{fontenc}
\usepackage{amsmath,amssymb}
\DeclareMathAlphabet{\mathbbdigit}{U}{bbold}{m}{n}
\pdfmapfile{+bbold.map}
\usepackage{booktabs,array}
\usepackage{graphicx}
\usepackage{xcolor}
\usepackage{pifont}
\usepackage{algorithm}
\usepackage[noend]{algpseudocode}
\usepackage{microtype}
\usepackage{soul}
\usepackage{cite}
\usepackage[hidelinks]{hyperref}
\ifdefined\pdfsuppressptexinfo\pdfsuppressptexinfo=-1\fi
\DeclareUnicodeCharacter{2212}{\ensuremath{-}}
\DeclareUnicodeCharacter{00D7}{\ensuremath{\times}}
\DeclareUnicodeCharacter{00B1}{\ensuremath{\pm}}
\DeclareUnicodeCharacter{2191}{\ensuremath{\uparrow}}
\DeclareUnicodeCharacter{2193}{\ensuremath{\downarrow}}
\DeclareUnicodeCharacter{2192}{\ensuremath{\rightarrow}}
\DeclareUnicodeCharacter{0394}{\ensuremath{\Delta}}
\DeclareUnicodeCharacter{03A3}{\ensuremath{\Sigma}}
\DeclareUnicodeCharacter{03B1}{\ensuremath{\alpha}}
\DeclareUnicodeCharacter{03B2}{\ensuremath{\beta}}
\DeclareUnicodeCharacter{00B7}{\ensuremath{\cdot}}
\DeclareUnicodeCharacter{2019}{'}
\DeclareUnicodeCharacter{201C}{``}
\DeclareUnicodeCharacter{201D}{''}

\graphicspath{{figs/}}
\input{supp_map.tex}

\begin{document}
\hyphenation{CounterSign ShareGPT yuxinghan}
\newcommand{\FigScale}{0.97}
\markboth{IEEE Transactions on Image Processing}{Wang \MakeLowercase{\textit{et al.}}: CounterSign}
\title{CounterSign: Selective Correction of Object Hallucinations in Large Vision-Language Models Using Internal Signals}
\author{Yufei~Wang, Jie~Wang, Yuchen~Deng, Shixun~Zhang, Weicheng~Xue, and Yuxing~Han
\thanks{\textit{(Corresponding author: Yuxing Han.)}}
\thanks{Yufei Wang, Jie Wang, and Yuchen Deng are with the Tsinghua Shenzhen International Graduate School, Tsinghua University, Shenzhen 518055, China, and also with Pengcheng Laboratory, Shenzhen 518055, China.}
\thanks{Shixun Zhang and Weicheng Xue are with Pengcheng Laboratory, Shenzhen 518055, China.}
\thanks{Yuxing Han is with the Tsinghua Shenzhen International Graduate School, Tsinghua University, Shenzhen 518055, China (e-mail: yuxinghan@sz.tsinghua.edu.cn).}}
\maketitle

\begin{abstract}
Large vision-language models generate image captions widely used as information sources and training data, but still suffer from object hallucination, where captions mention absent objects.
Most existing mitigation methods intervene whether or not a hallucination occurs, rather than fixing only errors while preserving correct content (selective correction).
In this work, we identify two complementary internal signals of these models: internal generation states, which are highly discriminative of hallucination as objects are written, and internal visual evidence, which distinguishes present from absent object classes independently of the generated text.
Based on these findings, we propose CounterSign, a novel decoding method.
CounterSign divides correction between the two signals and intervenes within one decoding run, without external models or weight changes.
It first flags suspicious mentions with a decoder-state alarm, then retains those with sufficient visual evidence and retracts the others.
Finally, it rolls decoding back to the start of each retracted mention and rewrites the rest of the caption using only visually supported classes.
Extensive experiments on four models from two generations and at two generation lengths show that CounterSign significantly outperforms state-of-the-art methods, more than halving the proportion of captions containing hallucinations on every model while preserving caption quality, with inference time close to that of decoding without intervention.
\begin{figure}[!t]\centering\includegraphics[width=\columnwidth]{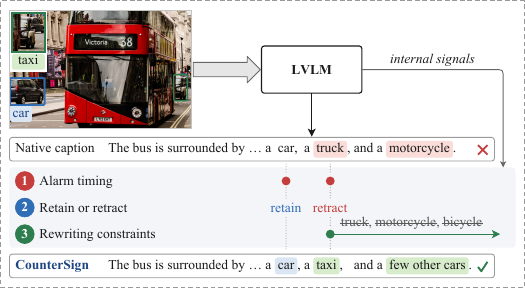}
\caption{Real example of selective correction with InstructBLIP. The native caption mentions truck and motorcycle, neither of which is in the image. The alarm flags car and truck (\ding{182}); evidence retains car and retracts truck (\ding{183}). From the point where truck is retracted, CounterSign bans classes in the excluded band at every word start (\ding{184}), and the rewrite names taxi (in the car class; enlarged at the upper left) and a few other cars. Pink marks hallucinated objects left in a caption, blue a flagged mention retained by the evidence veto, and green a correct rewrite; struck-through words were retracted or rolled back.}
\label{fig:case}
\end{figure}
\end{abstract}

\begin{IEEEkeywords}
Hallucination mitigation, image captioning, internal states, large vision-language models, object hallucination, visual evidence.
\end{IEEEkeywords}

\section{Introduction}\label{sec:intro}

\IEEEPARstart{D}{etailed} image captions generated by large vision-language models (LVLMs) are widely used as information sources, both as answers presented directly to users and as training data for downstream models at scale \cite{ref10,ref29}.
Hallucination, however, remains a central reliability problem for generative foundation models \cite{ref20,ref47}.
In image captioning, its most direct form is object hallucination: a caption mentions objects that are absent from the image.
Once a caption containing hallucinations is treated as factual or enters training data, its errors propagate further.
Nevertheless, hallucinated objects account for only a small fraction of object mentions in the evaluated captions.
On our main evaluation set, only 4.5\%--8.3\% of object mentions (words or phrases in a caption that refer to an object) are hallucinated in the short captions that four LVLMs generate without intervention (hereafter, native captions).
These LVLMs are the 7B models LLaVA-1.5 \cite{ref34}, InstructBLIP \cite{ref12}, and mPLUG-Owl2 \cite{ref57}, as well as the newer 8B model Qwen3-VL \cite{ref04}.
Ideally, correction should therefore be selective: it should intervene only at a hallucinated mention, change the text from that point onward, and preserve the preceding text verbatim.
Hallucination-free captions would then be returned unchanged, and the computational cost would remain close to that of decoding without intervention.
Selective correction must address three questions (Fig.~\ref{fig:case}): alarm timing, the decision to retain or retract, and rewriting constraints.

\begin{figure*}[!t]
\centering
\includegraphics[width=\FigScale\textwidth]{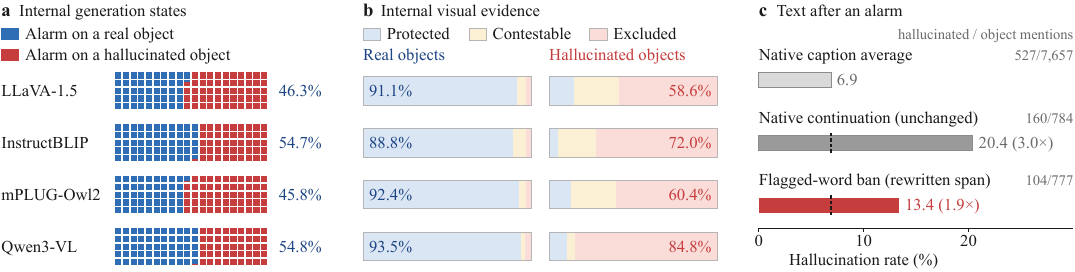}
\caption{Key quantities behind findings (1)--(3) (panels a--c). (a) Where the alarms of each model fall. Each square is 1\% of the model's alarms, and the printed value is the share on real objects. (b) Evidence bands of the real and the hallucinated objects mentioned in native captions. (a) and (b) use the main evaluation set. (c) Hallucination rates on a separate analysis set of 500 images, pooled over the four models. The native continuation is the unchanged text that native decoding produces after the first retracted mention. Flagged-word ban is the text regenerated from the rollback point with only the flagged word banned. Both include only images where rollback occurs, and the dashed marks show the native caption average.}
\label{fig:findings}
\end{figure*}

\looseness=-1
Previous studies show that the hidden states of language models encode information about the truth of statements \cite{ref03,ref28}, and the hidden states of LVLMs can also indicate hallucination at each token \cite{ref13}.
On the visual side, object information is concentrated in visual tokens corresponding to object regions \cite{ref40}, and object presence can be read from image representations \cite{ref22}.
However, it remains insufficiently explored whether these internal signals can support selective correction, that is, whether they can (i) reliably raise an alarm when an object mention is generated, (ii) decide whether to retain or retract a flagged mention when the proportion of hallucinated mentions (the base rate) is low, and (iii) constrain rewriting after a retraction so that it no longer generates objects absent from the image.

In terms of how they intervene, most existing methods for mitigating object hallucination are not selective.
They intervene whether or not a hallucination occurs.
Detection-and-backtracking methods, including TruthPrInt \cite{ref13}, REVERSE \cite{ref54}, HB \cite{ref25}, and SADT \cite{ref53}, are closest to selective correction: they backtrack to rewrite or regenerate only when suspicious content is detected.
Yet they all treat an alarm directly as a decision, so false alarms on real objects also trigger rewriting.
Because real objects far outnumber hallucinated ones, false alarms still make up a considerable share of alarms even when a detector discriminates very well.
Moreover, none of these methods specifies which objects a rewrite may generate after backtracking.

\looseness=-1
We investigate whether these three questions can be addressed reliably and efficiently using only the internal signals of the model being corrected.
To this end, we examine two internal signals of LVLMs.
The first is the internal generation state: decoder hidden states and generation statistics when an object mention is generated.
The second is internal visual evidence: information in visual tokens about whether each object class is present.
On these four models, we read each of the two signals with a linear readout module fitted to the internal representations of the frozen model.
The module that reads the internal generation state is called the Decoder-State Alarm (hereafter, the alarm), and the one that reads internal visual evidence is called the Visual Evidence Head.
Our analysis of the two signals then yields three findings (Fig.~\ref{fig:findings}):

(1) Internal generation states can identify hallucinated object mentions with high discriminative power.
On all four models, the alarm distinguishes hallucinated from real-object mentions with an area under the receiver operating characteristic curve (AUROC) above 0.95.
It flags 72\%--91\% of hallucinated mentions and fewer than one in ten real-object mentions.
Real-object mentions, however, are more than ten times as numerous as hallucinated ones, so 46\%--55\% of alarms still fall on real objects.
Alarms are therefore suited only to triggering examination and cannot be used directly as decisions.

(2) Internal visual evidence can be read from visual tokens before generation begins, is unaffected by the generated text, and reliably distinguishes present from absent object classes, with an AUROC of 0.97--0.98 on all four models.
It cannot point to where in a caption an error occurs, but it is suited to deciding whether to retain or retract a flagged mention and to restricting the object classes that rewriting may generate to those supported by the image.

(3) Text after an alarm is more prone to hallucination.
On images where a retraction occurs, about 20\% of the object mentions that follow the first retracted mention in the native caption are hallucinated (pooled over the four models), roughly three times the native caption average.
Even when the flagged word is banned after rollback, about 13\% of rewritten object mentions are still hallucinated, about twice that average.

These findings indicate that raising alarms and making decisions should be divided between the two signals.
Rewriting after rollback is still conditioned on the same generated text and is easily swayed by language priors, so the constraints on rewriting must come from visual evidence that is independent of the generated text.

\looseness=-1
Based on these findings, we propose CounterSign, a novel decoding method.
Specifically, during prefilling, when the model has read the image and the instruction but has not yet generated any text, the visual evidence head reads an evidence score for every object class from the visual tokens in a single pass.
The head assigns the classes, from strongest to weakest evidence, to the protected, contestable, and excluded bands.
During decoding, whenever an object mention is completed, the alarm reads the internal generation state and produces a risk score.
A score above the threshold raises an alarm.
If the flagged mention belongs to a class in the protected band, the evidence vetoes the alarm and the mention is retained.
Otherwise, the mention is retracted, subject to retraction caps, and decoding rolls back to the start of its first word.
The text before that point is kept verbatim.
From the earliest rollback point to the end of the caption, classes in the excluded band cannot be generated, and rewritten mentions are checked by the alarm as usual.

We comprehensively evaluate CounterSign on these four LVLMs, at two generation lengths (short captions of up to 64 new tokens and long captions of up to 512 new tokens), and on multiple object hallucination benchmarks.
The results show that CounterSign significantly outperforms state-of-the-art methods.
For short captions on the three 7B models, its proportion of captions containing hallucinations is 37\%--68\% lower, in relative terms, than that of the best published method for each model.
Compared with native decoding, that is, decoding by the model without intervention, it reduces this proportion in short captions by 58.4\%--82.1\% on the four models and retains 95.4\%--97.3\% of the object recall of native decoding.
At this length, CounterSign takes only 1.06--1.15 times the runtime of native decoding.
For long captions, it reduces this proportion by 52.5\%--78.1\% on the four models, retains 93.6\%--95.9\% of the object recall, and takes 1.13--1.19 times the runtime of native decoding.
Our main contributions are as follows.

\begin{enumerate}
\item
We frame selective correction of object hallucination as three questions: alarm timing, the decision to retain or retract, and rewriting constraints.
We find that two internal signals of LVLMs can divide the work of addressing these questions.
\item
Based on these findings, we propose CounterSign, a novel decoding method.
It consists of three components: the decoder-state alarm, the evidence veto, and evidence-constrained rewriting.
All interventions are completed within a single decoding run, without calling external models or modifying model weights, and every decision and its basis are recorded in a decision log.
\item
We conduct comprehensive experiments on four widely used LVLMs from two generations, including the newer Qwen3-VL, at two generation lengths and on multiple object hallucination benchmarks.
The results show that CounterSign significantly outperforms state-of-the-art methods.
It substantially reduces object hallucination while preserving object recall, caption quality, and yes/no question-answering ability, and its runtime is close to that of native decoding.
Signal analyses and component ablations further support the design in which the two internal signals divide the work and complement each other.
\end{enumerate}

\section{Related Work}\label{sec:related}

\subsection{Methods for Mitigating Object Hallucination}

\looseness=-1
Training methods \cite{ref33,ref43,ref60,ref61} and parameter and representation editing methods \cite{ref32,ref35,ref56,ref62} modify the model itself or its representations.
Most of these modifications apply to every input and every decoding step, so correct content is also subject to intervention.
Decoding methods modify the output distribution or attention during generation \cite{ref11,ref21,ref24,ref36,cvg}.
These methods intervene at every decoding step or every object-related token without requiring a hallucination at that position, so hallucination-free captions are also subject to intervention.
Post-generation correction methods rewrite captions after decoding \cite{ref59,ref64}.
Post-generation processing also includes filtering, which accepts or rejects whole captions \cite{ref27}.
These methods must run an additional external model or rewriter on every caption, and the unit they rewrite, accept, or reject is always the whole caption.
Modifying the model or its representations can therefore change outputs that were already correct, and post-generation correction adds the cost of an extra model to every caption.

\subsection{Detection-and-Backtracking Intervention and Constrained Decoding}

\looseness=-1
Detection-and-backtracking methods first determine whether the content generated so far is erroneous and then backtrack to rewrite or regenerate it \cite{ref13,ref25,ref53,ref54}.
TruthPrInt uses a multilayer perceptron that reads hidden states to detect hallucinations at object tokens.
After an alarm, it backtracks to the token with the lowest confidence earlier in the current sentence.
It then excludes candidates already selected, selects alternatives in turn, and decodes again \cite{ref13}.
SADT \cite{ref53} uses a logit lens, which maps intermediate representations through the output layer to the vocabulary, to interpret the semantics of image regions attended to by object words.
A mismatch between this interpretation and the object word is judged to be a hallucination.
Verifier-guided decoding (VGD) \cite{vgd} rolls back decoding to the start of a mention whose attention readout exceeds a threshold and rewrites greedily with that object and its synonyms suppressed.

Lexically constrained decoding requires the output to include or exclude specified words \cite{ref19,ref37}.
In video captioning, a correction method based on visual evidence replaces object words judged to be hallucinated, with replacements chosen by a separately trained hallucination classifier \cite{ref52}.
Both detection-and-backtracking methods and this replacement method treat an alarm directly as a decision: false alarms on real objects also trigger backtracking or replacement, so correct object mentions are rewritten or removed.
Although SADT uses visual signals, its consistency check is itself the alarm, with no second signal to review it.
None of TruthPrInt, REVERSE \cite{ref54}, HB \cite{ref25}, SADT, and VGD restricts which objects may appear in the rewritten text beyond the flagged object and its synonyms.
In short, these methods either leave the objects allowed in rewriting unspecified or rely on separately trained models or externally supplied words.
None of them defines this scope with visual evidence from the model being corrected, so the rewritten text can still contain hallucinated objects (Section~\ref{sec:h3}).

\subsection{Reading Internal Model Signals}

The work closest to our visual evidence head uses a logit lens to read object presence from image representations and then applies knowledge erasure to make image features linearly orthogonal to the features of hallucinated objects \cite{ref22}.
However, this untrained logit-lens readout only checks whether an answer word is present in the image.
This and other studies \cite{ref07,ref23,ref28} use internal signals to modify activations, attention, visual tokens, or image representations and then generate or regenerate the whole caption with the modified model.
They cannot guarantee that correct text already generated will be preserved verbatim.

Unlike all of the methods above, CounterSign separates alarms from decisions, which is its fundamental difference from detection-and-backtracking methods.
It bases both the decision and the rewriting constraints on the model's own internal visual evidence.
Among published detection-and-backtracking and constrained decoding methods for frozen LVLMs, none uses the model's own visual evidence both to veto alarms and to constrain rewriting.
Table~\ST{mechanism} compares the methods item by item.

\section{Exploratory Analysis of Two Internal Signals}\label{sec:signals}

This section examines whether two internal signals of the model being corrected can support selective correction.

\subsection{Reading Internal Signals and Analysis Setup}\label{sec:setup-signals}

\textbf{Notation and labels.} Let \(\mathcal M\) be a frozen LVLM that, given an image \(I\) and an instruction (prompt) \(Q\), generates tokens one at a time to produce a caption \(\mathbf s=(s_1,\dots,s_T)\) of \(T\) tokens.
Object-word recognition rules map each object mention \(m\) to a class \(c(m)\) in the object class vocabulary \(\mathcal O\).
Let \(\mathcal O^{+}(I)\subseteq\mathcal O\) be the set of ground-truth classes, that is, the classes actually present in image \(I\), and let the indicator variable \(z_m=\mathbbdigit{1}[c(m)\notin\mathcal O^{+}(I)]\) mark whether mention \(m\) is hallucinated.
Neither \(\mathcal O^{+}(I)\) nor \(z_m\) is observable during decoding.
Our analyses and experiments follow the standard setup in object hallucination research.
The vocabulary comprises the 80 object classes in MS COCO \cite{ref31}, object words for each class come from the commonly used synonym list \cite{ref46}, and \(\mathcal O^{+}(I)\) is determined from COCO instance annotations and human reference captions.
We analyze four LVLMs: LLaVA-1.5-7B \cite{ref34}, InstructBLIP-7B \cite{ref12}, mPLUG-Owl2-7B \cite{ref57}, and Qwen3-VL-8B-Instruct \cite{ref04}, hereafter abbreviated as LLaVA-1.5, InstructBLIP, mPLUG-Owl2, and Qwen3-VL, respectively.

\looseness=-1
\textbf{Decoder-state alarm.} Determining when to raise an alarm requires estimating, as each object mention is completed, how likely it is to be hallucinated, that is, the probability \(r_m=\Pr(z_m=1\mid\text{generation state})\).
A hallucinated mention lacks support from the image, so its generation depends more on language priors and on the text already written.
This leaves traces in the model's internal state: attention shifts toward the generated text, and uncertainty about the selected token increases.
The Decoder-State Alarm (hereafter, the alarm) therefore reads two parts of the internal generation state: the decoder hidden states, with one linear readout at each of \(J=28\) readout locations that pair 4 anchor types with 7 decoder layers, and 4 generation statistics \(\boldsymbol\psi_m\) at the mention's first token (the share of attention assigned to generated text, that share normalized by position, the entropy of the output distribution, and the negative log-likelihood of the selected token).
After standardization, a logistic function combines both parts into a risk score \(d_m\):
\begin{equation}
\begin{aligned}
u_{m,j}&=\mathbf a_j^{\top}\bar{\mathbf h}^{(l_j)}_{\phi_j(m)}+a_{j,0},\\
d_m&=\Big[1+\exp\!\big(-\mathbf g^{\top}[\tilde{\mathbf u}_m;\tilde{\boldsymbol\psi}_m]-g_0\big)\Big]^{-1},\\
\mathrm{alarm}(m)&\iff d_m>\delta.
\end{aligned}
\label{eq:1}
\end{equation}
\looseness=0
Here, \(j=1,\dots,J\) indexes the readout locations, and \(l_j\) and \(\phi_j(m)\) are the layer and anchor of readout location \(j\).
\(\bar{\mathbf h}^{(l)}_{\phi}\) is the average of the hidden states of layer \(l\) over anchor \(\phi\), \(u_{m,j}\) is the readout value at location \(j\), \(\mathbf u_m=(u_{m,1},\dots,u_{m,J})\), and \([\cdot;\cdot]\) denotes vector concatenation.
Tildes denote standardization.
The readout parameters are \((\mathbf a_j,a_{j,0})\), the combination parameters are \((\mathbf g,g_0)\), and \(\delta\) is the alarm threshold.
The anchors, layers, and generation statistics are defined in Table~\ST{config}.

\looseness=-1
\textbf{Visual evidence head.} Whether an object is present depends only on the image itself.
The image's \(N\) visual tokens, \(\mathbf v_1,\dots,\mathbf v_N\), are already available during prefilling, before any text is generated.
The Visual Evidence Head (hereafter, the evidence head) uses these visual tokens to estimate the probability that each class \(c\) is present in the image, \(q_c(I)=\Pr(c\in\mathcal O^{+}(I)\mid\mathbf v_1,\dots,\mathbf v_N)\).
A single region showing an object is sufficient to establish its presence, so the evidence head computes a linear match score \(\lambda_{ci}\) for the class at each visual token and aggregates these scores with a smooth maximum into an evidence score \(e_c(I)\).
It divides the classes using an exclusion threshold \(\vartheta_{\mathrm{ex}}\) and a protection threshold \(\vartheta_{\mathrm{pr}}\), with \(\vartheta_{\mathrm{ex}}<\vartheta_{\mathrm{pr}}\):
\begin{equation}
\begin{aligned}
e_c(I)&=\log\frac{1}{N}\sum_{i=1}^{N}\exp\!\left(\lambda_{ci}\right),\quad
\lambda_{ci}=\boldsymbol\omega_c^{\top}\tilde{\mathbf v}_i+\omega_{c,0},\\
\mathcal P(I)&=\{c:e_c(I)\ge\vartheta_{\mathrm{pr}}\},\quad
\mathcal A(I)=\{c:e_c(I)\ge\vartheta_{\mathrm{ex}}\},\\
\mathcal X(I)&=\mathcal O\setminus\mathcal A(I).
\end{aligned}
\label{eq:2}
\end{equation}
Here, \(\tilde{\mathbf v}_i\) is the standardized visual token \(i\), \(\boldsymbol\omega_c\) and \(\omega_{c,0}\) are the weight and bias for class \(c\), and \(\mathcal P(I)\), \(\mathcal A(I)\setminus\mathcal P(I)\), and \(\mathcal X(I)\) are the protected, contestable, and excluded bands, with \(\mathcal A(I)\) the set of allowed classes.
The scores for all classes form the evidence profile \(\mathbf e(I)=(e_c(I))_{c\in\mathcal O}\), computed once per image.

\textbf{Fitting the readout modules and setting thresholds.} We fit the two readout modules separately for each model, keeping the LVLM weights fixed.
The alarm is fitted on captions that the model generates for 4,000 COCO val2014 images, and the evidence head on image-level class labels of COCO train2014 images, 64,500 for the three 7B models and 1,000 randomly sampled from that set for Qwen3-VL (the fitting objectives are given in Table~\ST{config}).
The resulting \(d_m\) (Eq.~\eqref{eq:1}) and \(e_c(I)\) (Eq.~\eqref{eq:2}) can be viewed as estimates of a monotonic transformation of \(r_m\) and \(q_c(I)\), respectively, so a decision requires only comparing a score with a threshold.
The alarm threshold \(\delta\) is set on the alarm fitting data, the protection threshold \(\vartheta_{\mathrm{pr}}\) on a separate set of 300 val2014 calibration images, and the exclusion threshold \(\vartheta_{\mathrm{ex}}\) is fixed at 1 for all four models (Table~\ST{config}).

\textbf{Analysis data and statistical units.} The main evaluation set comprises 1,500 randomly sampled COCO val2014 images.
Without intervention, each model generates one short caption (up to 64 new tokens) and one long caption (up to 512 new tokens) per image using greedy decoding (the native captions).
The images used to train and validate the evidence head, fit the alarm, and calibrate the protection threshold are all disjoint from the images used for caption evaluation (Table~\ST{data}).
The statistical unit for the alarm is a logged mention: any object mention scored by the alarm when CounterSign (Section~\ref{sec:method}) runs on the main evaluation set, including mentions later discarded by rollback.

\subsection{Discrimination of Hallucinated Mentions by Internal\texorpdfstring{\protect\\}{ }Generation States}\label{sec:h1}
\begin{figure}[!t]
\centering
\includegraphics[width=\FigScale\columnwidth]{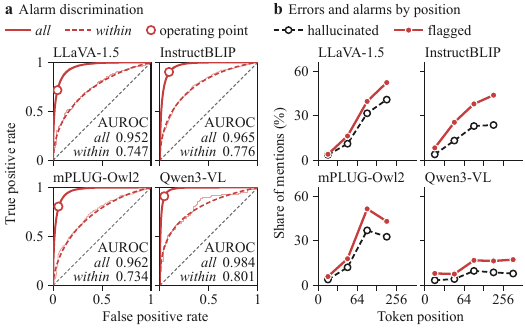}
\caption{Decoder-state alarm on the main evaluation set. (a)~ROC curves on short captions for all logged mentions (all) and flagged mentions only (within). (b)~Proportions of mentions that are hallucinated or flagged in each interval of token positions, in long captions.}
\label{fig:alarm}
\end{figure}

\looseness=-1
Internal generation states identify hallucinated mentions with high discriminative power (Fig.~\ref{fig:alarm}(a)).
For short captions on the main evaluation set, the alarm achieves an AUROC of 0.952--0.984 in distinguishing hallucinated from real-object mentions.
At the alarm threshold \(\delta\), it detects 72\%--91\% of hallucinated mentions and flags only 4.5\%--9.4\% of real-object mentions, raising 0.18--0.72 alarms per image on average.
The distribution of alarm positions in captions matches that of hallucinations (Fig.~\ref{fig:alarm}(b); Table~\ST{position}).

\looseness=-1
However, high discrimination does not mean that every alarm is correct.
Across the four models, only 3.9\%--7.9\% of logged mentions are hallucinated, and real-object mentions outnumber hallucinated mentions more than tenfold.
As a result, 45.8\%--54.8\% of alarms flag objects that are present in the image (\hyperref[fig:findings]{Fig.~\ref*{fig:findings}(a)}).
Let the hallucination base rate be \(\pi=\Pr(z_m=1)\), and let \(\mathrm{TPR}\) and \(\mathrm{FPR}\) be the alarm's true positive rate and false positive rate at threshold \(\delta\).
The probability that an alarm actually points to a hallucination (the precision of the alarm) is
\begin{equation}
\Pr(z_m=1\mid d_m>\delta)=\frac{\mathrm{TPR}\,\pi}{\mathrm{TPR}\,\pi+\mathrm{FPR}\,(1-\pi)}.
\label{eq:4}
\end{equation}
At a low base rate, many alarms therefore flag real objects even when the false positive rate is small.
If every alarm led directly to retracting the flagged mention, all of these real-object mentions would be removed.
This problem is also hard to solve simply by raising the alarm threshold.
Among flagged mentions alone (the within curves in Fig.~\ref{fig:alarm}(a); Table~\ST{signals}), the risk score's AUROC for distinguishing hallucinated from real objects is only 0.73--0.80.
Raising the threshold to eliminate false alarms would therefore also leave a considerable fraction of hallucinated mentions undetected.
An alarm only indicates that a mention warrants examination and cannot by itself justify retracting it.
Whether to retain or retract a flagged mention must be decided by evidence independent of the generation process.

\subsection{Discrimination of Object Presence by Internal Visual Evidence}\label{sec:h2}
\begin{figure}[!t]
\centering
\includegraphics[width=\FigScale\columnwidth]{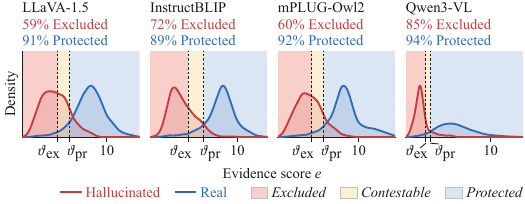}
\caption{Distributions of visual evidence scores for real and hallucinated objects in native short captions on the main evaluation set. Above each panel: the proportions of hallucinated objects in the excluded band and of real objects in the protected band.}
\label{fig:evidence}
\end{figure}

Internal visual evidence reliably distinguishes object classes present in an image from those that are absent (Fig.~\ref{fig:evidence}).
Across all image × class pairs in the main evaluation set, the evidence score achieves an AUROC of 0.97--0.98 in determining whether a class appears in the image.
After classes are assigned to evidence bands using the two thresholds, 59\%--85\% of hallucinated objects in native captions fall in the excluded band, while 89\%--94\% of real objects fall in the protected band (Table~\ST{bands}).
Only 3.0\%--3.7\% of real objects fall in the excluded band.
The evidence profile does not indicate where in a caption an error occurs.
These results indicate that internal visual evidence is suited to deciding, at an alarm, whether to retain or retract the flagged mention and to defining the object classes allowed in rewriting, but it should not initiate retraction on its own (Table~\ST{decisions}).

\subsection{Hallucination Rates After Alarms and Rewriting Constraints}\label{sec:h3}

After a mention is retracted, the position where rewriting takes place is itself prone to hallucination.
To investigate this, we generate short captions with the four models on a separate analysis set of 500 val2014 images as follows.
If the class of a flagged mention is not in the protected band, decoding rolls back to the start of that mention's first word and keeps the text before it verbatim.
After the rollback, only the first token of the flagged word is banned at that position, so the word cannot be generated there again (hereafter, Flagged-word ban).
\hyperref[fig:findings]{Fig.~\ref*{fig:findings}(c)} compares the hallucination rate (the proportion of object mentions that are hallucinated) in three settings: the native caption average, the native continuation (the mentions generated by native decoding after the mention that triggers the first rollback), and the rewritten span under Flagged-word ban (the text from the earliest rollback point to the end of the caption), the latter two counted only on images where rollback occurs.

Pooled over the four models, 20.4\% of mentions in native continuations are hallucinated, about three times the native caption average of 6.9\%.
With only the flagged word banned after rollback, 13.4\% of mentions in the rewritten spans are still hallucinated.
For each of the four models, this rate is higher than its own native caption average (Table~\ST{afteralarm}).

Flagged-word ban changes which words can be selected at the original position, but the model's conditional distribution that produced the error stays the same.
Classes that frequently co-occur with the retracted class and are also absent from the image can still be generated.
These observations indicate that the objects allowed during rewriting must be defined by information independent of the generated text.
The internal visual evidence in Section~\ref{sec:h2} meets this requirement: it is available before any text is generated and identifies, by class, the objects supported by the image.

Together, the three findings suggest distinct roles for the two internal signals: internal generation states determine when to examine a mention, and internal visual evidence determines the decision and the scope of rewriting.

\section{The CounterSign Method}\label{sec:method}

\begin{figure*}[!t]
\centering
\includegraphics[width=\FigScale\textwidth]{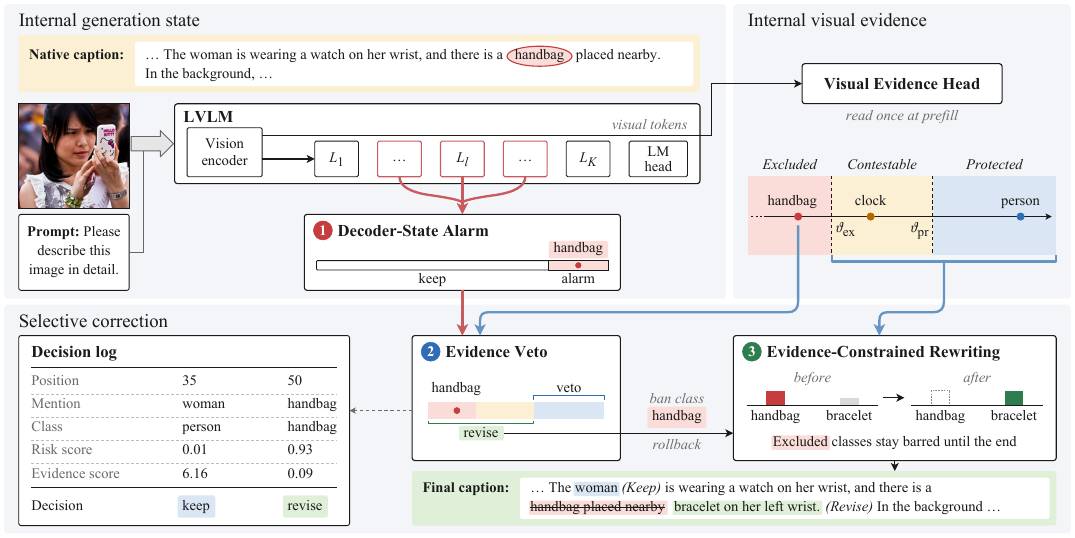}
\caption{Overview of CounterSign. The name reflects double verification: a flagged mention must also be checked against visual evidence before it can be retained. The decoder-state alarm (\ding{182}) reads the internal generation state when each object mention is completed and produces a risk score. A score above the threshold \(\delta\) (the boundary between pink and white) raises an alarm. During prefilling, the visual evidence head reads an evidence profile once. Using the exclusion threshold \(\vartheta_{\mathrm{ex}}\) and the protection threshold \(\vartheta_{\mathrm{pr}}\) as boundaries on the evidence score, it assigns object classes to the excluded, contestable, and protected bands. If a flagged mention's class lies in the protected band, the evidence vetoes the alarm and the mention is retained (\ding{183}). Otherwise, the mention is retracted, decoding rolls back to the start of its word, and rewriting proceeds under the evidence constraints (\ding{184}).}
\label{fig:overview}
\end{figure*}

\subsection{Problem Formulation and Method Overview}\label{sec:problem}

Selective correction aims to retract only hallucinated mentions during generation, retain real-object mentions that are falsely flagged, and prevent rewriting after a retraction from introducing new hallucinations.
CounterSign still selects tokens greedily at each decoding step, banning individual tokens only at positions where a rollback has occurred:
\begin{equation}
s_t=\arg\max_{w\notin\mathcal B(\mathbf s_{<t})}\ \log p_{\mathcal M}\!\left(w\mid I,Q,\mathbf s_{<t}\right).
\label{eq:5}
\end{equation}
Here, \(w\) is a candidate token, \(p_{\mathcal M}\) is the output distribution of \(\mathcal M\), and \(\mathbf s_{<t}=(s_1,\dots,s_{t-1})\) is the text already generated before position \(t\) (hereafter, the prefix).
The set \(\mathcal B(\mathbf s_{<t})\) contains the tokens banned when the prefix is \(\mathbf s_{<t}\).

Decisions are made at the level of object mentions.
A mention is considered complete only when the next word after it has been fully generated or the caption ends, by which point its word form and class are determined.
Its decision \(V(m)\) is made at the position \(t_m\) at which it is completed, and each mention receives at most one decision.
In this setting, selective correction is a decision policy applied to each object mention, with the aim of minimizing hallucinated mentions in the final caption without removing real-object mentions.
Fig.~\ref{fig:overview} shows the overall procedure, and Algorithm~\ref{alg:1} summarizes the decoding of a single caption in execution order.

\input{tables/alg1.tex}

\subsection{Evidence Veto and Decisions to Retain or Retract}\label{sec:veto}

\looseness=-1
CounterSign combines the two signals into a single decision rule:
\begin{equation}
V(m)=
\begin{cases}
\text{keep}, & d_m\le\delta,\\
\text{veto}, & d_m>\delta\ \text{and}\ c(m)\in\mathcal P(I),\\
\text{revise}, & d_m>\delta,\ c(m)\notin\mathcal P(I),\\
 & n<n_{\max}\ \text{and}\ k(\mathbf s_{<b_m})<k_{\max},\\
\text{halt}, & \text{otherwise}.
\end{cases}
\label{eq:6}
\end{equation}
Here, \(b_m\) is the position at which the first word of mention \(m\) starts, \(n\) is the number of retractions already performed for the caption, and \(k(\mathbf s_{<b_m})\) is the number of retractions already performed with \(\mathbf s_{<b_m}\) as the prefix.
The caps on these two counts are \(n_{\max}\) and \(k_{\max}\), respectively (values are given at the bottom of Algorithm~\ref{alg:1}).
Of the four values of Eq.~\eqref{eq:6}, keep and veto retain the mention, and revise retracts it.
Halt means that no new retractions are performed, while decoding continues as usual.

The evidence veto (Evidence Veto, \ding{183} in Fig.~\ref{fig:overview}) applies to flagged mentions whose classes lie in the protected band.
In this case, visual evidence overrides the alarm, and the mention stays in the caption unchanged.
Retracting a mention therefore requires two conditions to hold at the same time: the alarm must flag it, and the image must not provide sufficient evidence to override that alarm.
The two signals have asymmetric roles: visual evidence can override an alarm but cannot initiate a retraction on its own.

Overriding an alarm requires strong evidence, so evidence can veto an alarm only when the class lies in the protected band.
Allowing a class to appear in rewriting requires only moderate evidence, because rewritten mentions are checked again by the alarm until a halt decision is reached.

\subsection{Word-Start Rollback and Evidence-Constrained Rewriting}\label{sec:rewrite}

\looseness=-1
Section~\ref{sec:h3} shows that merely banning the flagged word from being generated again is not enough to constrain rewriting.
CounterSign therefore uses word-start rollback and evidence-constrained rewriting (Evidence-Constrained Rewriting, \ding{184} in Fig.~\ref{fig:overview}) so that rewriting is constrained by visual evidence.
When the decision for mention \(m\) is to retract it, decoding rolls back to \(b_m\), the start of \(m\)'s first word, and discards all subsequent text.
The first token of that word is banned after the same prefix, preventing the word from being generated again at that position:
\begin{equation}
\begin{aligned}
&V(m)=\text{revise}\ \Longrightarrow\ \mathbf s\leftarrow\mathbf s_{<b_m},\\
&\quad\mathcal B(\mathbf s_{<b_m})\leftarrow\mathcal B(\mathbf s_{<b_m})\cup\{s_{b_m}\},\\
&\quad n\leftarrow n+1,\quad k(\mathbf s_{<b_m})\leftarrow k(\mathbf s_{<b_m})+1,\\
&\quad b^{*}\leftarrow\min(b^{*},b_m).
\end{aligned}
\label{eq:7}
\end{equation}
Here, \(s_{b_m}\) is the token previously generated at position \(b_m\), that is, the first token of the retracted word.
The earliest rollback point is denoted \(b^{*}\) and equals \(\infty\) when no rollback has occurred.
A mention's class is determined by the whole word, and an object word often comprises multiple tokens.
Rollback therefore operates on whole words, discarding the retracted word and the few tokens already generated after it.
Each object mention before the start of that word already received a decision when it was completed, so rollback need not go past the start of the word, and all preceding text is preserved verbatim.
The output distribution at the rollback point was computed during earlier decoding, so rollback itself requires no additional forward pass.

The entire continuation after a rollback is generated by the same model given the same prefix as the retracted mention.
Evidence constraints therefore apply from the earliest rollback point to the end of the caption, rather than only at the retracted position:
\begin{equation}
\forall\,b,t:\quad b^{*}\le b\le t\ \Longrightarrow\ \mathbf s_{b:t}\notin\bigcup_{c\in\mathcal X(I)}\mathcal F^{+}(c).
\label{eq:8}
\end{equation}
Here, \(\mathbf s_{b:t}=(s_b,\dots,s_t)\) is a text span that starts and ends at word boundaries, and \(\mathcal F^{+}(c)\) contains all word forms of class \(c\), each consisting of one or more words.
Equation~\eqref{eq:8} requires the text after the earliest rollback point to contain no word form of any excluded class.
If the greedy choice completes such a form, decoding follows the first two operations in Eq.~\eqref{eq:7}: it rolls back to the start of the form and bans its first token.
The set \(\mathcal F^{+}(c)\) comprises synonyms of class \(c\) supplied by the object-word recognition rules, together with their singular, plural, and capitalization variants.
It also contains compounds written as separate words, such as tooth brush, and variants formed by adding nonstandard suffixes to the same stem.
The detailed rules for identifying spelling variants, including the rule in line 6 of Algorithm~\ref{alg:1}, are given in the supplementary material.
Equation~\eqref{eq:8} is enforced up to the caps on rollbacks triggered by evidence constraints, which are listed with their values at the bottom of Algorithm~\ref{alg:1}.

\subsection{Properties and Computational Cost}\label{sec:props}

The rules above directly yield the following properties.
Let \(\mathbf s\) be the final caption and \(\mathbf s^{\mathrm{nat}}\) the output of native decoding by the same model.
Let \(\mathbbdigit{1}_{\mathrm{halt}}\) indicate whether any mention receives a halt decision during decoding, and \(\mathbbdigit{1}_{\mathrm{cap}}\) indicate whether any of the caps on rollbacks triggered by evidence constraints is reached.
Then
\begin{subequations}\label{eq:10}
\begin{gather}
\mathbf s_{<b^{*}}=\mathbf s^{\mathrm{nat}}_{<b^{*}},\qquad b^{*}=\infty\ \Longrightarrow\ \mathbf s=\mathbf s^{\mathrm{nat}}; \label{eq:10a}\\
\mathbbdigit{1}_{\mathrm{halt}}=0\ \Longrightarrow\ \forall\,m\in\mathbf s:\ d_m\le\delta\ \lor\ c(m)\in\mathcal P(I); \label{eq:10b}\\
\mathbbdigit{1}_{\mathrm{cap}}=0\ \Longrightarrow\ \forall\,m\in\mathbf s,\ b_m\ge b^{*}:\ c(m)\in\mathcal A(I); \label{eq:10c}\\
\Delta N_{\mathrm{fwd}}\le T_{\mathrm{rb}}+1. \label{eq:10d}
\end{gather}
\end{subequations}
Here, \(m\in\mathbf s\) means that \(m\) is a mention in the final caption, \(\Delta N_{\mathrm{fwd}}\) is the number of language model forward passes that CounterSign uses beyond the \(T\) passes that native decoding needs for a caption of \(T\) tokens, and \(T_{\mathrm{rb}}\) is the total number of tokens discarded by all rollbacks, including those triggered by evidence constraints.
Equation~\eqref{eq:10a} formalizes selective correction: intervention changes only the text after the earliest rollback point, and the output before that point is identical, word for word, to the output of native decoding.
Captions with no retraction (\(b^{*}=\infty\)), including those whose alarms are all vetoed, are returned unchanged.
Equation~\eqref{eq:10b} states that, as long as no mention receives a halt decision, the final caption contains no flagged mention whose alarm was not vetoed.
Equation~\eqref{eq:10c} states that, as long as none of the caps on rollbacks triggered by evidence constraints is reached, the rewritten span contains only object classes from the set of allowed classes.
Equation~\eqref{eq:10d} gives an upper bound on the number of additional forward passes.
Each discarded token costs one additional forward pass, and at most one final forward pass is added beyond that.
Every decision is recorded in a decision log (Fig.~\ref{fig:overview}), \(\mathcal D=\{(b_m,m,c(m),d_m,e_{c(m)}(I),V(m))\}\).
Every change to a caption corresponds to a log entry, allowing each intervention to be traced and checked.

Beyond the forward passes bounded by Eq.~\eqref{eq:10d}, the evidence profile is computed only once per image, and at each decoding step the method also reads the hidden states and generation statistics already obtained in the forward pass and checks the newly completed word.
Unlike decoding methods that add forward passes or beam candidates at every step, CounterSign runs additional forward passes only for tokens regenerated after a rollback and computes risk scores only at object mentions.

\section{Experiments}\label{sec:exp}

\subsection{Experimental Setup}\label{sec:setup}

\textbf{Models and comparison methods.} We evaluate CounterSign on the four LVLMs in Section~\ref{sec:setup-signals}, comparing it with published methods on the three 7B models (LLaVA-1.5, InstructBLIP, and mPLUG-Owl2) and with native decoding on Qwen3-VL (Section~\ref{sec:apply}).
The comparison methods include two standard decoding strategies, greedy decoding (Greedy) and beam search (Beam), and five published methods from three lines of work: the decoding methods OPERA \cite{ref21} and HALC \cite{ref11}, the parameter and representation editing methods Nullu \cite{ref56} and PTI \cite{ref62}, and the detection-and-backtracking method TruthPrInt \cite{ref13}.
All methods use the same images, the same captioning instruction (``Please describe this image in detail.''), and the same generation lengths. The exact prompts and decoding settings are provided in Tables~\ST{config} and~\ST{baselines}.
Greedy, Beam, and the published methods are run using their respective official public code, with the officially recommended hyperparameters for the published methods, as specified in their code or original papers. Models not covered by the official code are integrated following the publicly documented procedures.
CounterSign is run using our implementation.
Native decoding (Native) denotes greedy decoding of the same model in our implementation, without CounterSign.
Relative reductions and recall retention are measured against greedy decoding without intervention: CounterSign uses Native as its reference, whereas Beam and the published methods use Greedy in their public code.

\textbf{Evaluation data.} The main evaluation set and the two generation lengths follow Section~\ref{sec:setup-signals}.
The ablation set contains another 500 randomly sampled val2014 images, disjoint from all other sets used to evaluate captions in this study.
All runtimes are measured on a fixed subset of 50 images from a separately drawn set of val2014 images (the timing set), and the size and purpose of each evaluation set are listed in Table~\ST{data}.

\textbf{Evaluation metrics.} CHAIRs is the proportion of captions containing hallucinations, defined as captions with at least one hallucinated mention.
CHAIRi is the proportion of object mentions that are hallucinated \cite{ref46}.
Recall is the proportion of ground-truth classes in the images that are mentioned in the captions.
Relative reduction is the proportional decrease in a hallucination metric from its reference, and recall retention is the ratio of Recall to the reference Recall.

\textbf{Statistical analysis and timing.} The statistical unit is the image, and each method generates one caption per image.
Differences in CHAIRs are assessed using a two-sided exact McNemar test paired by image \cite{ref39}, with a significance level of 0.05.
We report 95\% confidence intervals for the paired differences in CHAIRs, CHAIRi, and Recall, for relative reductions and their differences between methods, and for recall retention.
Intervals are computed with a bias-corrected and accelerated (BCa) bootstrap paired by image \cite{ref14}, using 10,000 resamples.
A difference or relative reduction whose interval excludes 0 is regarded as significant.
Holm correction \cite{ref67} is applied to the 24 CHAIRs comparisons between CounterSign and each of the other 8 rows for the same model in Table~\ref{tab:1} (all \(p\)-values and intervals are provided in Tables~\ST{paired} and~\ST{native}).
Timing is performed on a single NVIDIA GeForce RTX 5090 GPU with a batch size of 1, and each runtime ratio is the shortest total batch runtime of 3 runs divided by that of the method's own reference (Table~\ST{runtime}).

\begin{table}[!t]
\centering
\caption{Object hallucination for CounterSign and published methods on the three 7B models (main evaluation set, 1,500 images)}
\label{tab:1}
\begingroup\footnotesize\setlength{\tabcolsep}{0.5pt}\renewcommand{\arraystretch}{1.05}
\begin{tabular*}{\columnwidth}{@{\extracolsep{\fill}}l*{6}{c}@{}}
\toprule
 & \multicolumn{2}{c}{LLaVA-1.5} & \multicolumn{2}{c}{InstructBLIP} & \multicolumn{2}{c}{mPLUG-Owl2} \\
\cmidrule(lr){2-3}\cmidrule(lr){4-5}\cmidrule(lr){6-7}
Method & CHAIRs$\downarrow$ & CHAIRi$\downarrow$ & CHAIRs$\downarrow$ & CHAIRi$\downarrow$ & CHAIRs$\downarrow$ & CHAIRi$\downarrow$ \\
\midrule
Greedy & 18.47{\scriptsize$\pm$2.30} & 6.42 & 23.07{\scriptsize$\pm$2.32} & 8.35 & 19.80{\scriptsize$\pm$2.80} & 7.50 \\
Beam & 18.80{\scriptsize$\pm$0.35} & 6.38 & 19.53{\scriptsize$\pm$3.49} & 6.97 & 17.27{\scriptsize$\pm$3.11} & 6.12 \\
OPERA & 17.00{\scriptsize$\pm$1.51} & 6.17 & 18.73{\scriptsize$\pm$3.03} & 6.96 & 18.60{\scriptsize$\pm$3.64} & 7.17 \\
HALC & 17.67{\scriptsize$\pm$3.19} & 6.32 & 18.67{\scriptsize$\pm$2.61} & 6.46 & 18.07{\scriptsize$\pm$2.14} & 6.65 \\
Nullu & 16.60{\scriptsize$\pm$1.31} & 6.10 & 19.80{\scriptsize$\pm$3.89} & 7.75 & 16.00{\scriptsize$\pm$4.26} & 6.07 \\
PTI & 12.27{\scriptsize$\pm$0.99} & 4.96 & 15.93{\scriptsize$\pm$2.19} & 5.35 & 20.07{\scriptsize$\pm$3.06} & 7.61 \\
TruthPrInt & 12.00{\scriptsize$\pm$3.17} & 4.48 & 20.67{\scriptsize$\pm$2.66} & 7.35 & 11.47{\scriptsize$\pm$1.81} & 4.38 \\
Native & 18.27{\scriptsize$\pm$2.34} & 6.35 & 22.80{\scriptsize$\pm$2.25} & 8.31 & 19.80{\scriptsize$\pm$2.80} & 7.50 \\
CounterSign & \textbf{\phantom{0}7.60}{\scriptsize$\pm$0.69} & \textbf{2.88} & \textbf{\phantom{0}5.13}{\scriptsize$\pm$0.61} & \textbf{1.93} & \textbf{\phantom{0}6.20}{\scriptsize$\pm$1.04} & \textbf{2.50} \\
\bottomrule
\end{tabular*}
\par\vspace{3pt}\begin{minipage}{\columnwidth}\raggedright Note: Values are percentages over all 1,500 images, with one caption of up to 64 new tokens per image. $\pm$ is the standard deviation of CHAIRs across three disjoint random subsets of 500 images. Bold denotes the best value in each column. CounterSign has significantly lower CHAIRs than every other row for the same model (McNemar tests with Holm correction over 24 comparisons; largest adjusted $p$-value: $1.2\times10^{-7}$).\end{minipage}
\endgroup
\end{table}

\subsection{Object Hallucination Compared With State-of-the-Art\texorpdfstring{\protect\\}{ }Methods}\label{sec:compare}

\looseness=-1
On the main evaluation set (Table~\ref{tab:1}), CounterSign achieves significantly lower CHAIRs and CHAIRi than the two standard decoding strategies, native decoding, and all five published methods on every model.
It reduces the proportion of captions containing hallucinations to 7.60\%, 5.13\%, and 6.20\% for LLaVA-1.5, InstructBLIP, and mPLUG-Owl2, respectively.
Compared with the published method that has the fewest captions containing hallucinations on each model (TruthPrInt for LLaVA-1.5 and mPLUG-Owl2, and PTI for InstructBLIP), CounterSign further reduces this proportion by 37\%, 68\%, and 46\%, respectively, in relative terms.
Its CHAIRi is also 36\%--64\% lower in relative terms than the lowest CHAIRi among published methods on each model.
In 12 of the 15 comparisons across the three models and five published methods, CounterSign's proportion of captions containing hallucinations is less than half that of the comparison method.
Relative to each method's own reference, published methods reduce this proportion by at most 42.1\%.
CounterSign's reduction exceeds that of the published method with the largest reduction on each model by 23.4--48.4 percentage points and is significantly greater than the reduction achieved by every published method.

CounterSign also has the lowest CHAIRs and CHAIRi on every model in each of three disjoint random subsets of 500 images.
These results show that CounterSign significantly outperforms state-of-the-art methods, whether measured by the absolute proportion of captions containing hallucinations or by the relative reduction.
Even compared with the best results for short captions reported in the OPERA, HALC, Nullu, and TruthPrInt papers, CounterSign has lower CHAIRs and CHAIRi on the corresponding models (Table~\ST{published}).

\subsection{Caption Quality and Preservation of Correct Content}\label{sec:preserve}

On the three 7B models, CounterSign reduces the proportion of captions containing hallucinations by 58.4\%--77.5\%, with recall retention of 95.4\%--97.3\%.
Overlap with human reference captions and caption length remain essentially unchanged.
The absolute change is at most 0.023 points in BLEU-4 \cite{ref42} (corpus level, five human captions per image, 0--100 scale) and at most 0.03 words in mean word count (Table~\ST{allmethods}).
On LLaVA-1.5 and mPLUG-Owl2, CounterSign also has higher Recall than TruthPrInt, the published method with the fewest captions containing hallucinations (69.39\% versus 66.86\%, and 66.25\% versus 64.64\%, respectively).
This indicates that CounterSign reduces object hallucination without sacrificing caption quality.

\begin{figure*}[!t]
\centering
\includegraphics[width=\FigScale\textwidth]{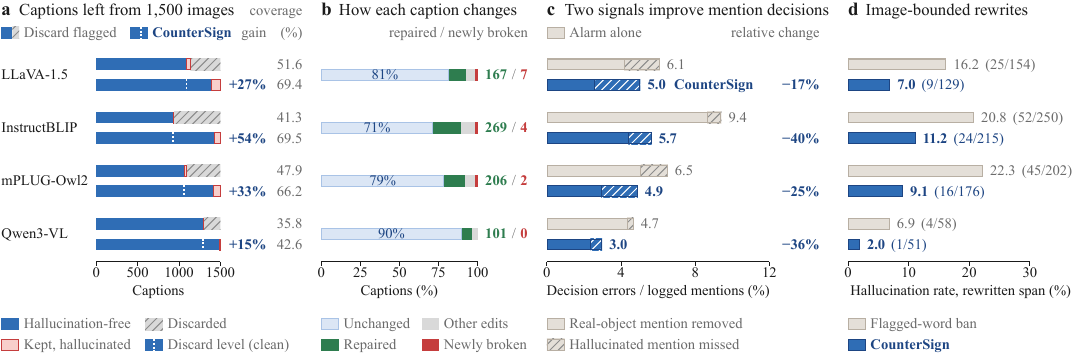}
\caption{Preservation of correct content and roles of the two internal signals (four models, short captions). (a) Repair at flagged positions versus discarding whole captions on the main evaluation set. Gain is the increase in the number of hallucination-free captions relative to discarding whole captions, and coverage denotes dataset-level object coverage. (b) Breakdown of CounterSign's changes on the same set, where Repaired and Newly broken denote captions from which hallucination was removed and captions in which it was introduced. (c) Decision errors for the alarm alone (Alarm alone, retract on every alarm) and CounterSign on logged mentions from the main evaluation set, without decoding again. (d) Hallucination rates in rewritten spans (from the earliest rollback point onward) on the ablation set. Parentheses give the number of hallucinated mentions / number of object mentions.}
\label{fig:analysis}
\end{figure*}

Another way to reduce object hallucination in a dataset is to discard whole captions that have been flagged.
Filters that discard whole noisy captions, such as BLIP's CapFilt \cite{ref27}, are commonly used to build image--text datasets, so we include a control, ``Discard flagged'', in which a native caption is discarded if the same alarm flags it at least once.
For the three 7B models, CounterSign's repair at flagged positions yields 27\%--54\% more hallucination-free captions than remain after discarding whole captions, and for Qwen3-VL it yields 15\% more (Fig.~\ref{fig:analysis}(a)).
Discarding whole captions reduces dataset-level object coverage, the share of ground-truth image \(\times\) class pairs mentioned in the retained captions, to 41\%--52\% for the three 7B models, compared with 66\%--70\% after repair.
Captions containing hallucinations themselves consist mainly of correct mentions.
For the three 7B models, 69.2\%--70.9\% of the object mentions in native captions containing hallucinations are correct.
This indicates that CounterSign preserves more correct content than discarding flagged captions.

At the level of individual captions, 71\%--90\% of short captions across the four models are identical word for word to the native captions (Fig.~\ref{fig:analysis}(b)).
Among changed captions, the numbers of captions with hallucination removed versus introduced are 167 versus 7, 269 versus 4, and 206 versus 2 for the three 7B models, respectively, and 101 versus 0 for Qwen3-VL.
By comparison, the published methods, each against its own reference, introduce hallucination into 35--126, 5--139, and 11--125 captions on the three 7B models, respectively (Table~\ST{pubchanges}).
Captions from which hallucination is removed also preserve the original correct content.
Among such captions with a nonempty set of originally correct classes (the ground-truth classes mentioned in the native caption), 86\%--91\% of short captions and 83\%--90\% of long captions mention all of those classes (Table~\ST{removed}).
These results confirm that CounterSign removes hallucination far more often than it introduces it while preserving correct content.

\begin{table}[!t]
\centering
\caption{Component ablations (ablation set, 500 images, up to 64 new tokens; cells report \textnormal{CHAIRs / Recall}, \%)}
\label{tab:2}
\begingroup\fontsize{7}{8.4}\selectfont\setlength{\tabcolsep}{1pt}\renewcommand{\arraystretch}{1.05}
\begin{tabular*}{\columnwidth}{@{\extracolsep{\fill}}>{\raggedright\arraybackslash\hangindent=0.6em\hangafter=1\relax}p{94pt}cccc@{}}
\toprule
 & LLaVA- & Instruct- & mPLUG- & Qwen3- \\[-2pt]
\multicolumn{1}{@{}l}{Configuration} & 1.5 & BLIP & Owl2 & VL \\
\midrule
\multicolumn{1}{@{}l}{Native (native decoding)} & 17.2/71.00 & 23.2/72.87 & 20.2/69.37 & \phantom{0}8.4/41.43 \\
\midrule
\multicolumn{5}{@{}l}{\emph{A Progressive addition}} \\
+ Alarm and rollback (retract on every alarm) & \phantom{0}7.4/68.40 & 11.2/67.42 & \phantom{0}9.4/65.96 & \phantom{0}1.4/39.32 \\
+ Evidence veto (Flagged-word ban) & \phantom{0}8.0/69.54 & 11.4/69.78 & \phantom{0}8.8/67.02 & \phantom{0}2.0/40.29 \\
+ Evidence-constrained rewriting (\textbf{CounterSign}) & \textbf{\phantom{0}6.8/69.13} & \textbf{\phantom{0}7.0/69.29} & \textbf{\phantom{0}5.2/66.94} & \textbf{\phantom{0}1.4/39.97} \\
\midrule
\multicolumn{5}{@{}l}{\emph{B Replacing one component}} \\
Alarm $\rightarrow$ none & \phantom{0}7.0/68.24 & 11.0/70.43 & \phantom{0}9.6/66.94 & \phantom{0}2.8/39.56 \\
Alarm $\rightarrow$ visual evidence alone & \phantom{0}4.0/64.01 & \phantom{0}5.2/66.86 & \phantom{0}4.2/64.83 & \phantom{0}1.0/39.16 \\
Evidence constraints $\rightarrow$ ban & \phantom{0}7.2/69.05 & \phantom{0}8.6/69.29 & \phantom{0}6.6/66.77 & \phantom{0}1.2/39.89 \\
\bottomrule
\end{tabular*}
\par\vspace{3pt}\begin{minipage}{\columnwidth}\raggedright Note: The statistical unit is the image, with one caption per configuration (single run). Bold: complete CounterSign. Retract on every alarm uses neither veto nor evidence constraints. Group B replaces one component, the rest fixed. Alarm $\rightarrow$ none: the evidence constraints are active from the first token on. Alarm $\rightarrow$ visual evidence alone: a mention is retracted whenever its evidence score is below the trigger threshold (Table~\ST{data}). Evidence constraints $\rightarrow$ ban: all word forms of the flagged class are banned.\end{minipage}
\endgroup
\end{table}

\subsection{Component Ablations and Roles of the Two Internal Signals}\label{sec:abl}

\textbf{Adding components progressively.} In Table~\ref{tab:2}, adding the alarm and rollback in the first stage produces the largest CHAIRs reduction of the three stages.
However, every alarm directly triggers retraction, which also lowers Recall.
Adding the evidence veto allows falsely flagged real-object mentions to remain in the captions during actual decoding.
Finally, adding evidence-constrained rewriting clearly reduces CHAIRs on all four models, with a relative reduction of 32.5\% for the four models combined, while Recall changes by less than 0.5 percentage points on every model.
The complete CounterSign configuration therefore achieves higher Recall than retracting on every alarm on all four models, as well as lower CHAIRs on the three 7B models.

\textbf{Replacing components.} When the alarm is removed and evidence constraints are always active from the first token on, only classes in the excluded band are blocked.
Hallucinated mentions whose classes fall in the contestable band are no longer retracted, so CHAIRs is 0.2--4.4 percentage points higher than with CounterSign.
The configuration that triggers retraction from visual evidence alone is of the same type as approaches that use visual consistency checks directly as alarms \cite{ref53}.
Its CHAIRs is 0.4--2.8 percentage points lower than that of CounterSign.
However, real-object mentions with evidence scores below the trigger threshold are retracted even without an alarm, so its Recall is 0.81--5.12 percentage points lower.
When the evidence constraints are replaced by a ban on all word forms of the flagged class, CHAIRs on the three 7B models is 0.4--1.6 percentage points higher than with CounterSign.
When the evidence head is fitted on only 1,000 training images, CHAIRs on the three 7B models remains 66\%--73\% lower than with native decoding (Table~\ST{trainsize}).
The model's own visual tokens thus already contain object class information in a linearly readable form.
None of the alternative configurations keeps Recall at or above CounterSign's level while producing no more captions containing hallucinations than CounterSign.

\textbf{Roles of the alarm and the evidence veto in decisions.} Fig.~\ref{fig:analysis}(c) compares two decision rules on the same logged mentions from the main evaluation set, without decoding again.
The alarm alone would incorrectly remove 148--590 real-object mentions, or 4.5\%--9.4\% of all real-object mentions.
The evidence veto preserves 38.3\%--49.2\% of these, and 74.1\%--89.8\% of the alarms it vetoes concern real-object mentions.
Counting incorrectly removed real-object mentions and missed hallucinated mentions together, CounterSign makes 17\%, 40\%, 25\%, and 36\% fewer decision errors than the alarm alone on the four models, respectively, while allowing only 10--35 additional hallucinated mentions through.

\textbf{Source of information for rewriting constraints.} Fig.~\ref{fig:analysis}(d) compares rewritten spans under two types of rewriting constraints on the ablation set.
The first configuration, Flagged-word ban (Section~\ref{sec:h3}, the ``+ Evidence veto (Flagged-word ban)'' row in Table~\ref{tab:2}), takes its rewriting constraints only from the flagged text, as detection-and-backtracking methods do \cite{ref13,ref54}, and the second is CounterSign, which uses visual evidence to define the classes allowed during rewriting.
For a given model, the two configurations generate text that is identical word for word before the first rollback, and rollback occurs on the same images.
For the four models combined, the hallucination rate in rewritten spans decreases from 19.0\% with Flagged-word ban to 8.8\% with CounterSign, a relative reduction of 53.9\% (Table~\ST{rewrite}).
These ablations support distinct roles for the two internal signals: the alarm determines when to flag a mention, while visual evidence determines whether to retain or retract it and which classes rewriting may include.

\begin{figure*}[!t]
\centering
\includegraphics[width=\FigScale\textwidth]{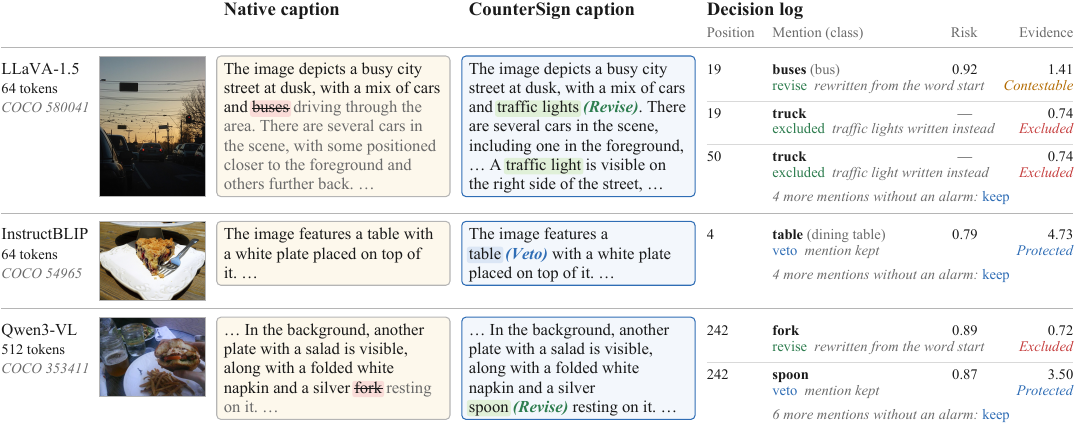}
\caption{Decisions and decision logs for individual captions on the main evaluation set. In the Native caption, pink highlighting with strikethrough marks hallucinated mentions, and gray text marks the native continuation after the first retracted mention. In the CounterSign caption, blue highlighting (Veto) marks flagged mentions retained by the evidence veto, and green highlighting marks replacement words generated after rollback. Those labeled (Revise) are rewrites after a retraction. Each log entry corresponds to a flagged mention or to a rollback triggered by evidence constraints (the latter has no risk score, shown as a dash). Entries give the word-start position (Position), risk score (Risk, \(d_m\)), evidence score (Evidence, \(e_{c(m)}(I)\)), decision, and evidence band, with a brief explanation of the outcome.}
\label{fig:logs}
\end{figure*}

Fig.~\ref{fig:logs} presents decision logs for three captions from the main evaluation set.
In the third row, the flagged fork is retracted and rewritten as spoon, which is also flagged but retained by the evidence veto.
The two alarms have similar risk scores, and what distinguishes them is the evidence score.
Users can review any change without rerunning the model.

\subsection{Inference Efficiency and Computational Cost}\label{sec:eff}

\looseness=-1
For short captions, CounterSign introduces little additional cost.
With up to 64 new tokens on the 50 timing images, it takes only 1.06--1.15 times the runtime of native decoding on the four models.
On the same 50 timing images, language model forward passes increase by only 4.8\%--5.5\% for the three 7B models.

\begin{figure*}[!t]
\centering
\includegraphics[width=\FigScale\textwidth]{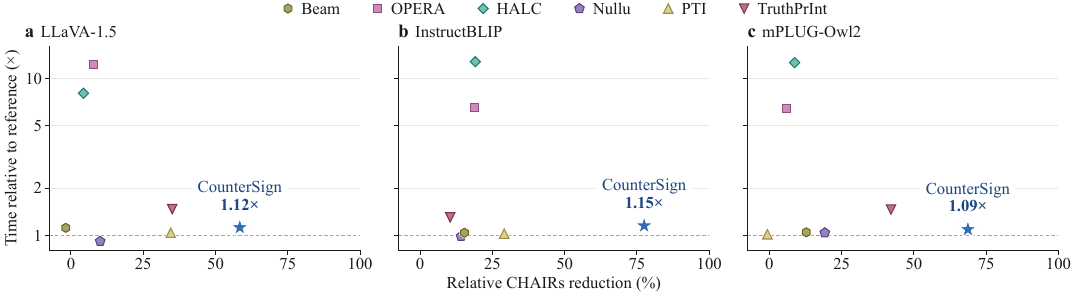}
\caption{Inference runtime and reduction in object hallucination. (a)--(c) show LLaVA-1.5, InstructBLIP, and mPLUG-Owl2, respectively. The horizontal axis is the relative reduction in CHAIRs for short captions on the main evaluation set. The vertical axis is the runtime ratio on the 50 timing images for captions of up to 64 new tokens (logarithmic scale). Both are calculated relative to each method's own greedy decoding without intervention (``reference'' in the figure).}
\label{fig:cost}
\end{figure*}

Other methods in the same runtime range (Beam, Nullu, and PTI) reduce the proportion of captions containing hallucinations by at most 34.5\%, compared with 58.4\%--77.5\% for CounterSign (Fig.~\ref{fig:cost}).
The detection-and-backtracking method TruthPrInt takes 1.30--1.47 times the runtime of Greedy.
Methods that modify the output distribution at each decoding step take longer but achieve much smaller reductions than CounterSign.
OPERA and HALC take 6.43--12.74 times the reference runtime, with reductions of only 4.3\%--19.1\%.
At a runtime close to that of native decoding, CounterSign achieves significantly greater reductions in hallucination than published methods on the three 7B models.
This shows that a large reduction in object hallucination does not require several times the inference time.

\subsection{Applicability Across Models, Generation Lengths, and Benchmarks}\label{sec:apply}

CounterSign is effective across four models from two generations and at both generation lengths (Table~\ST{qwen512}).
On the newer Qwen3-VL, the proportion of short captions containing hallucinations falls from 8.20\% to 1.47\% (an 82.1\% reduction), with recall retention of 96.5\%.
When the generation length limit is relaxed to 512 new tokens, 44\%--55\% of native captions across the four models contain hallucinated objects.
CounterSign significantly reduces this proportion by 52.5\%--78.1\% on the four models, lowering it to 10.3\% on Qwen3-VL.
Recall retention on the four models is 93.6\%--95.9\%.
At this length, CounterSign takes 1.13--1.19 times the runtime of native decoding on the 50 timing images, with 6.4\%--7.9\% more forward passes on the main evaluation set (Table~\ST{runtime}).

On the independent images and annotations of AMBER \cite{ref50}, CounterSign also reduces object hallucination for all four models (Table~\ref{tab:3}).
For the three 7B models, AMBER CHAIR falls from 4.7\%--5.4\% to 3.5\%--3.9\%, Hal (the proportion of responses containing hallucinations) decreases by 5.8--6.4 percentage points, and Cog (the proportion of mentions of objects prone to hallucination) is approximately halved.
Cover (the proportion of annotated objects mentioned) remains nearly unchanged across the four models, varying by no more than 0.6 percentage points.
When OPOPE \cite{ref11} is used to judge object existence from short captions on the main evaluation set, precision on the four models increases from 97.2\%--98.6\% to 99.2\%--99.9\%.
Improvements on both benchmarks indicate that CounterSign's reduction of object hallucination depends neither on the annotations of the main evaluation set nor on the CHAIRs scoring procedure.

\begin{table}[!t]
\centering
\caption{Evaluation results for CounterSign on independent annotations (AMBER) and object existence judgments (OPOPE)}
\label{tab:3}
\begingroup\footnotesize\setlength{\tabcolsep}{1pt}\renewcommand{\arraystretch}{1.05}
\begin{tabular*}{\columnwidth}{@{\extracolsep{\fill}}ll*{6}{c}@{}}
\toprule
 &  & \multicolumn{4}{c}{AMBER} & \multicolumn{2}{c}{OPOPE} \\
\cmidrule(lr){3-6}\cmidrule(lr){7-8}
Model & Decoding & CHAIR$\downarrow$ & Hal$\downarrow$ & Cog$\downarrow$ & Cover$\uparrow$ & P$\uparrow$ & F0.2$\uparrow$ \\
\midrule
LLaVA-1.5 & Native & 4.7 & 20.4 & 1.9 & \textbf{46.6} & 98.24 & 95.35 \\
 & CounterSign & \textbf{3.5} & \textbf{14.6} & \textbf{1.0} & 46.3 & \textbf{99.64} & \textbf{96.38} \\
InstructBLIP & Native & 5.4 & 23.3 & 2.1 & \textbf{47.9} & 97.15 & 94.52 \\
 & CounterSign & \textbf{3.9} & \textbf{16.9} & \textbf{1.0} & 47.3 & \textbf{99.57} & \textbf{96.35} \\
mPLUG-Owl2 & Native & 5.0 & 21.9 & 1.9 & \textbf{46.8} & 97.54 & 94.37 \\
 & CounterSign & \textbf{3.8} & \textbf{15.9} & \textbf{1.0} & 46.3 & \textbf{99.18} & \textbf{95.57} \\
Qwen3-VL & Native & 4.5 & 13.1 & 0.5 & \textbf{34.5} & 98.62 & 91.83 \\
 & CounterSign & \textbf{4.2} & \textbf{12.2} & \textbf{0.4} & 34.4 & \textbf{99.88} & \textbf{92.50} \\
\bottomrule
\end{tabular*}
\par\vspace{3pt}\begin{minipage}{\columnwidth}\raggedright Note: AMBER uses the 1,004 images from its generative task, with one caption of up to 64 new tokens per image. AMBER CHAIR is the proportion of mentioned objects absent from the image. OPOPE is computed from short captions on the main evaluation set. Precision (P) and F0.2 (the F-score with $\beta=0.2$, emphasizing precision) are macro-averaged across the three strategies. All values are percentages; bold denotes the better value within each model's two rows.\end{minipage}
\endgroup
\end{table}

CounterSign preserves the models' yes/no question-answering ability on POPE \cite{ref30} and MME \cite{ref16} (Table~\ST{popemme}).
It intervenes only when an object mention appears in the generated text.
Answers to yes/no questions generally contain no object mentions, so the model's answers are preserved.

\textbf{Application to large-scale caption generation.} Recap-DataComp-1B uses a captioning model with the LLaVA-1.5 architecture to recaption approximately 1.3 billion web images \cite{ref29}.
On evaluation subsets of the publicly released captions of this and three other projects \cite{ref06,ref10,ref26}, containing 3,218--6,253 images per project, 16.4\%--29.9\% of captions mention objects absent from the image (Table~\ST{pubcaptions}).
Integrating CounterSign into the Recap captioning model requires only fitting the alarm and the evidence head for this model with the same procedure.
On this model, CounterSign significantly reduces the proportion of captions containing hallucinations (Table~\ST{recap}).
When up to 64 new tokens are generated, the proportion decreases from 19.67\% to 6.93\%, a relative reduction of 64.7\%, with recall retention of 97.1\%.
With up to 128 new tokens, it decreases from 22.87\% to 7.53\%, a relative reduction of 67.1\%, with recall retention of 96.2\%.
On the 1,146 images shared by the main evaluation set and the officially released Recap captions, the proportion is 24.69\% for the officially released captions and 22.95\% for native decoding with the same weights.
CounterSign reduces it to 7.77\%, 68.6\% lower than for the officially released captions (Table~\ST{recap}).

\section{Discussion}\label{sec:disc}

\textbf{Design implications for selective correction.} Our analyses and experiments indicate that, when intervening in object hallucination during generation, alarms and decisions should be based on separate sources of information.
Where an object mention may go wrong can be read from the generation process itself, whereas whether the mentioned object exists can be determined only from the input image.
Because real-object mentions far outnumber hallucinated ones, a substantial proportion of alarms still flag real objects even when the alarm's false positive rate is low (Eq.~\eqref{eq:4}, Section~\ref{sec:h1}).
This relationship with the base rate does not depend on the particular model or detector.
From this we can infer that any generative pipeline that first detects errors and then corrects them needs a basis for its decisions that is independent of the detection signal.
The fewer hallucinations a generative model produces, the more the decision to retain or retract depends on evidence beyond the alarm.

\textbf{Practical implications for large-scale image caption generation.} Object hallucination is common in publicly released model-generated captions (Section~\ref{sec:apply}).
Correcting hallucinations directly as captions are generated can reduce, at the source, the hallucinated mentions released with the data.
Thus, if captions were regenerated from the same public weights with CounterSign, the resulting data would contain far fewer hallucinations than the released version, at a generation cost only slightly higher than that of native decoding.
This suggests that CounterSign is suited to large-scale image caption generation and data annotation.

\textbf{Limitations and future work.} Determining whether an object exists requires reliable annotations, but object-level annotations for an open vocabulary are difficult to obtain at scale.
Our main evaluation is therefore limited to object classes with existing annotations.
In addition, CounterSign needs to read the model's hidden states and visual tokens, so it applies to models whose internal states are accessible.
Finally, no existing method fully eliminates hallucination, and there is still no complete explanation of how object hallucination forms during decoding.
As vision-language models and evaluation benchmarks develop, testing and refining CounterSign on more types of models and under richer evaluation conditions is a worthwhile direction for further work.

\section{Conclusion}\label{sec:concl}

We study selective correction of object hallucination during LVLM generation and identify three questions it must address: alarm timing, the decision to retain or retract, and rewriting constraints.
We first explore two internal signals of the model and find that internal generation states locate suspicious object mentions with high discriminative power, but that, because real objects far outnumber hallucinated ones, about half of the alarms flag real objects.
Internal visual evidence, in contrast, is unaffected by the generated text.
It can determine whether a flagged mention should be retained or retracted and can delimit the scope of rewriting.
Based on these findings, we propose CounterSign, a novel decoding method in which internal generation states determine when to examine a mention, and visual evidence decides whether to retain or retract it and constrains rewriting after the retraction.
Our analyses and experiments reveal that the signals needed to correct object hallucination can be read directly from the model being corrected, and that intervention need only begin at a retracted object mention, without rewriting the entire caption.
The experimental results show that CounterSign significantly outperforms state-of-the-art methods, substantially reducing object hallucination while preserving object recall and caption quality.
On all four LVLMs from two generations and at both generation lengths, it reduces the proportion of captions containing hallucinations by more than half, while its runtime is only 1.06--1.15 times that of native decoding for captions of up to 64 new tokens and 1.13--1.19 times for up to 512.

\end{document}